\documentclass{article} %
\usepackage{iclr2027_conference,times}

\usepackage{amsmath,amsfonts,bm}

\def\eqref#1{equation~\ref{#1}}

\def\1{\bm{1}}

\def\vm{{\bm{m}}}

\def\vp{{\bm{p}}}

\def\vu{{\bm{u}}}

\def\vx{{\bm{x}}}

\def\vz{{\bm{z}}}

\def\mK{{\bm{K}}}

\def\mR{{\bm{R}}}

\DeclareMathAlphabet{\mathsfit}{\encodingdefault}{\sfdefault}{m}{sl}
\SetMathAlphabet{\mathsfit}{bold}{\encodingdefault}{\sfdefault}{bx}{n}

\DeclareMathOperator*{\argmin}{arg\,min}

\usepackage{hyperref}
\usepackage{url}
\hypersetup{colorlinks=true, linkcolor=blue!70!black, citecolor=blue!70!black, urlcolor=blue!70!black}
\makeatletter
\let\orig@hyper@natlinkstart\hyper@natlinkstart
\let\orig@hyper@natlinkend\hyper@natlinkend
\def\hyper@natlinkstart#1{\leavevmode\hbox\bgroup\orig@hyper@natlinkstart{#1}}
\def\hyper@natlinkend{\orig@hyper@natlinkend\egroup}
\makeatother
\usepackage{graphicx}
\usepackage{booktabs}
\usepackage[table]{xcolor}
\usepackage{pifont}
\usepackage{xspace}
\usepackage{wrapfig}
\usepackage{float}
\newcommand{\method}{Swivel\xspace}
\colorlet{revcolor}{black}   %
\newcommand{\rev}[1]{{\color{revcolor}#1}}
\colorlet{revxcolor}{revcolor}   %
\newcommand{\revx}[1]{{\color{revxcolor}#1}}
\newcommand{\websiteurl}{https://eyeline-labs.github.io/Swivel}   %
\definecolor{sitepink}{HTML}{E0218A}
\DeclareRobustCommand{\website}{\href{\websiteurl}{\textcolor{sitepink}{project page}}\xspace}
\definecolor{okgreen}{HTML}{2E7D32}
\definecolor{nored}{HTML}{C0392B}
\definecolor{oursblue}{HTML}{EAF2FB}
\newcommand{\cmark}{\textcolor{okgreen}{\ding{51}}}
\newcommand{\xmark}{\textcolor{nored}{\ding{55}}}
\usepackage{amssymb}
\usepackage{etoolbox}

\graphicspath{{figures/}}

\newif\ifshowtodo
\newif\ifshowstubs
\showtodotrue
\showstubsfalse
\DeclareRobustCommand{\todo}[1]{\ifshowtodo{\color{red}[TODO: #1]}\fi}
\newcommand{\pixx}{Pi3X}

\DeclareMathOperator{\stdop}{std}
\DeclareMathOperator{\meanop}{mean}
\newcommand{\SOthree}{\mathrm{SO}(3)}
\newcommand{\norm}[1]{\lVert #1 \rVert}
\newcommand{\veps}{{\bm{\epsilon}}}

\newif\ifshowcomments
\showcommentstrue

\definecolor{cZC}{HTML}{C0392B}  \definecolor{cRB}{HTML}{2E86C1}
\definecolor{cPD}{HTML}{1E8449}  \definecolor{cWH}{HTML}{D35400}
\definecolor{cYK}{HTML}{8E44AD}  \definecolor{cYL}{HTML}{0E7C66}
\definecolor{cCL}{HTML}{6D4C41}  \definecolor{cJR}{HTML}{C2185B}
\definecolor{cJW}{HTML}{827717}  \definecolor{cHX}{HTML}{3F51B5}
\definecolor{cYX}{HTML}{00838F}  \definecolor{cNY}{HTML}{455A64}
\definecolor{cLZ}{HTML}{BF360C}

\title{Swivel: Learning Rotation-Aware Video Motion Control from Real-World Videos}

\author{\normalfont Ziyu Chen\textsuperscript{1,2\dag}, Yuancheng Xu\textsuperscript{1}, Haoyue Xiao\textsuperscript{1,2\dag}, Ryan Burgert\textsuperscript{1}, Lvmin Zhang\textsuperscript{2}, Yash Kant\textsuperscript{1},\\
Chih-Hao Lin\textsuperscript{1,3\dag}, Wei-Lin Hsiao\textsuperscript{1}, Yanyu Li\textsuperscript{1}, Paul Debevec\textsuperscript{1}, Jiajun Wu\textsuperscript{2}, Ning Yu\textsuperscript{1}\\[4pt]
\normalfont\small \textsuperscript{1}Netflix \quad \textsuperscript{2}Stanford University \quad \textsuperscript{3}UIUC}

\newif\ifshowauthors
\showauthorsfalse    %
\makeatletter
\ifshowauthors
  \patchcmd{\@maketitle}{Anonymous authors\\Paper under double-blind review}{\@author}{}{\typeout{WARNING: author patch failed}}
\fi
\makeatother

\iclrfinalcopy %
\begin{document}

\maketitle
\begingroup\renewcommand{\thefootnote}{\dag}\footnotetext{Work done during an internship at Netflix.}\endgroup

\begin{abstract}
Motion control for video generation prescribes the translation and the rotation of the content of a clip. Training a model to follow an explicit rotation requires per-frame six-degree-of-freedom supervision that real footage does not provide. Prior work therefore relies on simulation or robotics data, but this introduces a domain shift for general motion editing. We present \method, a framework that learns 6-DoF video motion control from real-world video alone. It builds on an observation about 3D foundation models: from their outputs alone, the rigid parts of a clip can be proposed automatically and the 6-DoF motion of each part can be measured without any human marking, which turns ordinary footage into a large corpus of clips paired with 6-DoF trajectories. We then train a video diffusion model on this corpus for sparse but precise 6-DoF control, with rotating cubes in screen space as the condition signal, and the model supports both image-to-video generation and inpainting-based video editing. Results show that \method follows the 6-DoF motion signals more closely than prior motion controls and generates higher-quality videos at 720p than the baselines, and human evaluation shows a large preference for \method over the baselines. Code and video results are available on our project page: \href{\websiteurl}{\textcolor{sitepink}{\nolinkurl{https://eyeline-labs.github.io/Swivel}}}.
\end{abstract}

\section{Introduction}
\label{sec:intro}

Video generation models synthesise increasingly realistic footage from a text prompt.
However, a prompt only describes a clip, and many applications require the motion of a video to be specified exactly.
Motion control adds a signal that prescribes how the content should move, and the model generates a clip that follows it.
Such control is useful in production settings, for example when previsualising a shot, redirecting an action in existing footage or animating a character without a rig.

The signals in common use differ mainly in the expressiveness and flexibility of their control modality.
Sparse signals such as drags and point trajectories~\citep{motionctrl,draganything,tora,motionv2v} are inexpensive to author and specify the position of a subject in screen space or in 3D, but they make rotation hard to specify and often introduce ambiguity.
Dense signals such as warped noise and 3D tracking videos~\citep{gowiththeflow,das,motionprompting} gain expressivity from density alone, since orientation follows from the joint motion of many elements without being specified, but such a signal is hard to author by hand.
Six-degree-of-freedom (6-DoF) control requires a signal that specifies rotation as well as position, and neither end of this axis provides one that a user can author cheaply.

Training such a control requires clips paired with the signal that describes their motion.
For 2D signals, point trackers and pose estimators supply this pairing on ordinary footage.
Methods that need a 6-DoF signal face a harder problem, since such pairs are difficult to collect from real-world video.
Some methods work around it with a game engine or other synthetic data~\citep{3dtrajmaster,fmc}, and others use footage in which the hardware itself reports the pose, such as a robot arm~\citep{irasim}.
The rotation is then exact, but these sources introduce a domain shift when the model is applied to general video generation or editing.

ProxyPose~\citep{proxypose} estimates the rotation of a surface point by video-to-video diffusion, translating the input video into a proxy video of a coloured polyhedron anchored at a user-specified query point.
The procedure requires a video diffusion model per query point and is correspondingly expensive.
It further requires the user to designate the query point, whereas the motion in a clip already indicates where a measurement can be obtained.
The pipeline we introduce below avoids both limitations, and its estimates remain consistent with those of ProxyPose on the same query points, as Section~\ref{sec:exp_proxypose} shows.

\begin{figure}[t]
  \centering
  \includegraphics[width=\linewidth]{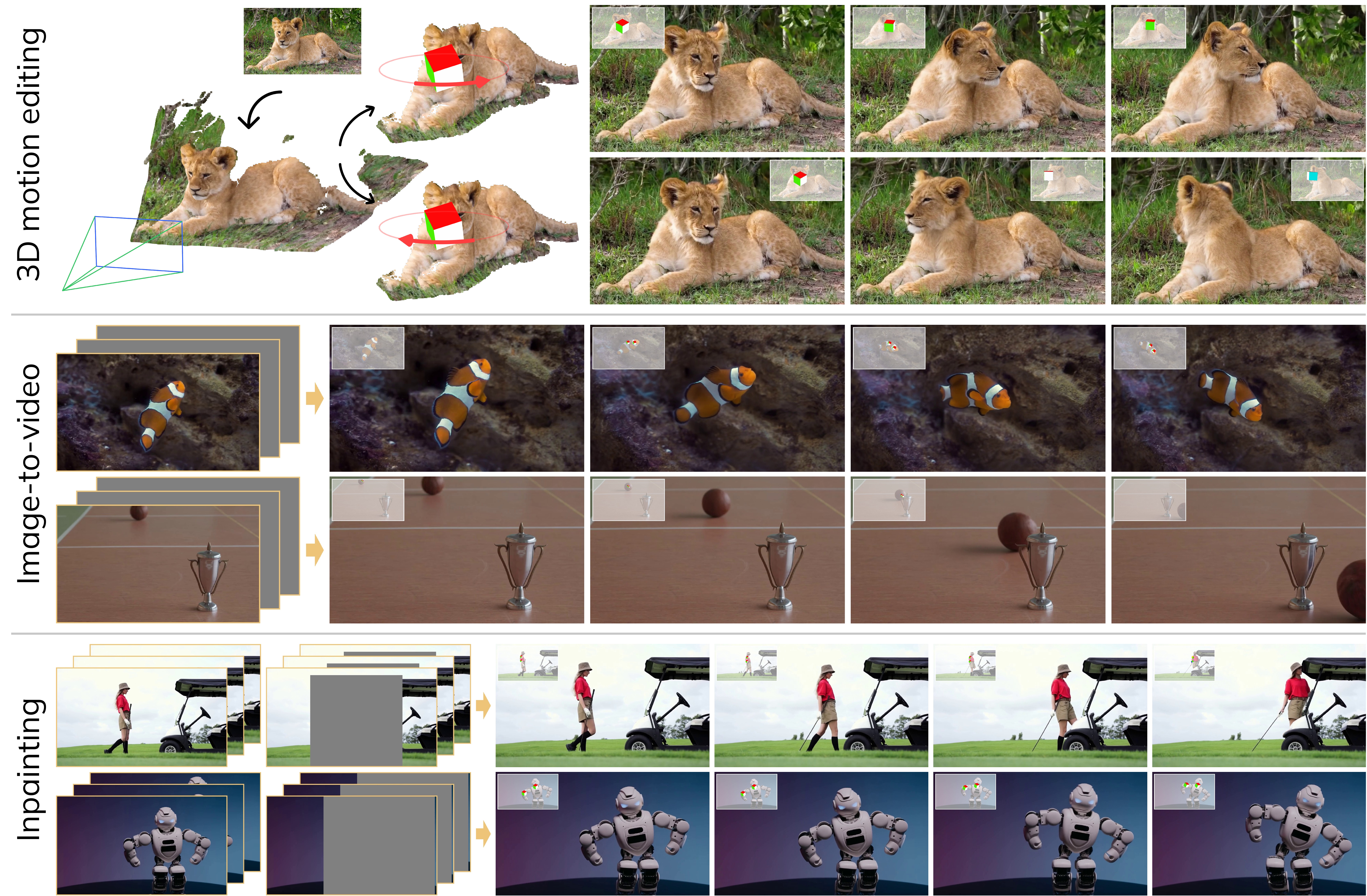}
  \caption{\textbf{6-DoF Motion-Controlled Video Generation and Editing.}
  \method specifies where a subject moves and how it rotates with a handful of 6-DoF cubes.
  The same control supports rotation-aware 3D motion editing of existing footage (top), image-to-video generation (middle) and inpainting-based motion editing (bottom).
  Each block shows its inputs and cube edits on the left, and each generated frame shows its cube condition as an inset.
  The video model is trained only on real-world clips whose 6-DoF motion our pipeline measures, with no synthetic data.}
  \label{fig:teaser}
\end{figure}

In this paper we present \method, a framework that learns 6-DoF motion control from real video alone.
Our data pipeline rests on a second observation: what 3D foundation models~\citep{pi3,sam3dbody,spatialtrackerv2} provide for an ordinary real-world clip suffices to (1) estimate the local 6-DoF motion of a rigid part accurately and at scale and (2) automatically propose the parts on which 6-DoF motion is most meaningful.
These models provide trajectories for surface points or template vertices.
A single trajectory does not define a rotation, but a group of trajectories that move rigidly together does, and we call such a group an anchor.
\method proposes anchors without manual specification, and the proposal generalises across categories of subject.
For a person, a human mesh recovery model~\citep{sam3dbody} fits a template mesh whose vertices partition the surface, so anchors are placed at body joints and each joint rotation is estimated from the vertices around it.
For an object no template exists, so a 3D point tracker~\citep{spatialtrackerv2} supplies dense 3D tracks, and anchors are placed where neighbouring tracks preserve a constant mutual distance because constant distance is the signature of a single rigid part.
\method then verifies every candidate and keeps only the reliable ones.

With this corpus we train a video diffusion model for both image-to-video generation and inpainting-based editing, where a handful of cubes specify the 6-DoF translation and rotation of a subject.
To condition the model on this 6-DoF motion signal, we project each cube into the 2D screen space as a coloured cube with depth-correct occlusion.
On our test clips the generated subject follows \rev{the rotation of its cubes more faithfully than prior motion controls and matches the best one in position}, with higher fidelity and lower FVD than the baselines, and in a human preference study its results \rev{are preferred} by a large margin.
For videos please refer to our \website. 

\section{Related Work}
\label{sec:related}

\begin{table}[t]
  \centering
  \caption{\textbf{Comparison with Prior Motion Control Methods.} \emph{Real}: no rendered or generated video in training; DaS mixes rendered clips in, PoseTraj pre-trains on them and MotionV2V trains on generated counterfactuals. \emph{Open Domain}: ordinary video rather than one capture rig or one subject category. \emph{Explicit 6-DoF}: the control sets both the position and the rotation of a box, entity, joint or end-effector. \emph{Part-Level}: the control attaches to parts of a subject rather than to the whole.}
  \label{tab:data}
  \vspace{2pt}
  \footnotesize
  \setlength{\tabcolsep}{6pt}
  \renewcommand{\arraystretch}{1.12}
  \begin{tabular}{@{}lcccc@{}}
    \toprule
    Method & Real & Open Domain & Explicit 6-DoF & Part-Level \\
    \midrule
    3DTrajMaster~\citep{3dtrajmaster} & \xmark & \xmark & \cmark & \xmark \\
    IRASim~\citep{irasim} & \cmark & \xmark & \cmark & \xmark \\
    Champ~\citep{zhu2024champ} & \cmark & \xmark & \cmark & \cmark \\
    PoseTraj~\citep{ji2025posetraj} & \xmark & \cmark & \xmark & \xmark \\
    VACE~\citep{jiang2025vace} & \cmark & \cmark & \xmark & \xmark \\
    CineMaster~\citep{wang2025cinemaster} & \cmark & \cmark & \xmark & \xmark \\
    Motion Prompting~\citep{motionprompting} & \cmark & \cmark & \xmark & \cmark \\
    Go-with-the-Flow~\citep{gowiththeflow} & \cmark & \cmark & \xmark & \cmark \\
    MotionV2V~\citep{motionv2v} & \xmark & \cmark & \xmark & \cmark \\
    Diffusion as Shader (DaS)~\citep{das} & \xmark & \cmark & \xmark & \cmark \\
    LooseControlVideo~\citep{bhat2026loosecontrolvideo} & \cmark & \cmark & \cmark & \xmark \\
    \rowcolor{oursblue} \textbf{\method(ours)} & \cmark & \cmark & \cmark & \cmark \\
    \bottomrule
  \end{tabular}
  
  \vspace{-1em}
\end{table}

\paragraph{Motion Control Modality.}
Motion-control methods differ in the conditioning signal.
Sparse signals are point paths given as drags~\citep{yin2023dragnuwa,draganything}, trajectories~\citep{motionctrl,tora,phung2026trace}, 3D point tracks~\citep{editbytrack} or Gaussian blobs~\citep{motionv2v}\rev{.}
\rev{Wan-Move~\citep{wanmove} guides generation with point trajectories in latent space, and Time-to-Move~\citep{ttm} takes a coarse reference animation for both object and camera motion.}
\rev{None of them specifies the 3D orientation of the subject explicitly.}
Dense signals are fields over the whole frame, such as warped noise~\citep{gowiththeflow}, dense point trajectories~\citep{motionprompting} or a rendered 3D tracking video~\citep{das}. They determine orientation through their density but are hard to edit by hand at inference.
Human animation conditions on 2D skeletons~\citep{animateanyone} or a template mesh~\citep{zhu2024champ}, but such templates do not extend to general subjects such as animals and objects.
Closest to ours are 3D controls given as entity poses~\citep{3dtrajmaster,fmc}, boxes with a camera path~\citep{wang2025cinemaster,xing2025motioncanvas}, 3D point trajectories~\citep{zhang2026symphomotion}, a 2D trajectory with rotation learned in synthetic pre-training~\citep{ji2025posetraj} or oriented boxes~\citep{bhat2026loosecontrolvideo}. Each uses rendered data, omits rotation or acts on whole subjects without part-level control.
As shown in Table~\ref{tab:data}, our cubes combine real footage, user-set rotation and part-level control.
\rev{We compare part-level with object-level control in Appendix~\ref{sec:appendix_objpart}.}

\paragraph{Sources of Rotation Supervision.}
For 6-DoF control of video generation, supervision has so far mostly come from a simulator~\citep{3dtrajmaster,fmc} or from a platform that reports its own pose~\citep{irasim}, which brings a domain shift for general video control.
Perceptual pipelines label real videos with boxes or tracks~\citep{wang2025cinemaster,das,zhang2026symphomotion}, but their training labels omit object rotation.
In CineMaster the boxes only translate, and the authors leave orientation control to future work because open-set pose estimators are lacking~\citep{wang2025cinemaster}.
Object pose estimators require depth, masks or CAD models~\citep{wen2023bundlesdf,wen2024foundationpose,ponimatkin2025freepose}.
ProxyPose tracks the rotation of a user-designated point by generating a proxy-cube video with a video diffusion model~\citep{proxypose}.
The per-point diffusion run is expensive at corpus scale and fails when the generated cube is distorted, whereas \method annotates all parts of a clip in one pass.

\paragraph{3D Foundation Models.}
Feed-forward 3D foundation models recover per-frame depth and cameras~\citep{pi3}, dense 3D point tracks~\citep{spatialtrackerv2} and human template meshes~\citep{sam3dbody} from ordinary monocular video.
They require no per-object input and scale to large corpora, but their outputs are point positions and template vertices rather than the rotation of a local part.
Dynamic reconstruction fits rigid motions to such tracks, but only by optimising each video separately~\citep{wang2025shapeofmotion,lei2024mosca}.
\method establishes that the rotation of local rigid parts is recoverable from these outputs alone.
It groups points whose mutual distances stay constant~\citep{ullman1979rigidity}, fits their rotation~\citep{kabsch} and keeps only verified fits.

\section{Method}
\label{sec:method}

\method consists of a pipeline that measures the 6-DoF scene dynamics of real videos, as described in Section~\ref{sec:data}.
In Section~\ref{sec:model}, we present the video model trained on the resulting real-world clips, with no synthetic or domain-specific data, which provides rotation-aware motion control for image-to-video generation and inpainting-based video editing.

\subsection{Real-World Data Curation}
\label{sec:data}

\begin{figure}[t]
  \centering
  \includegraphics[width=\linewidth]{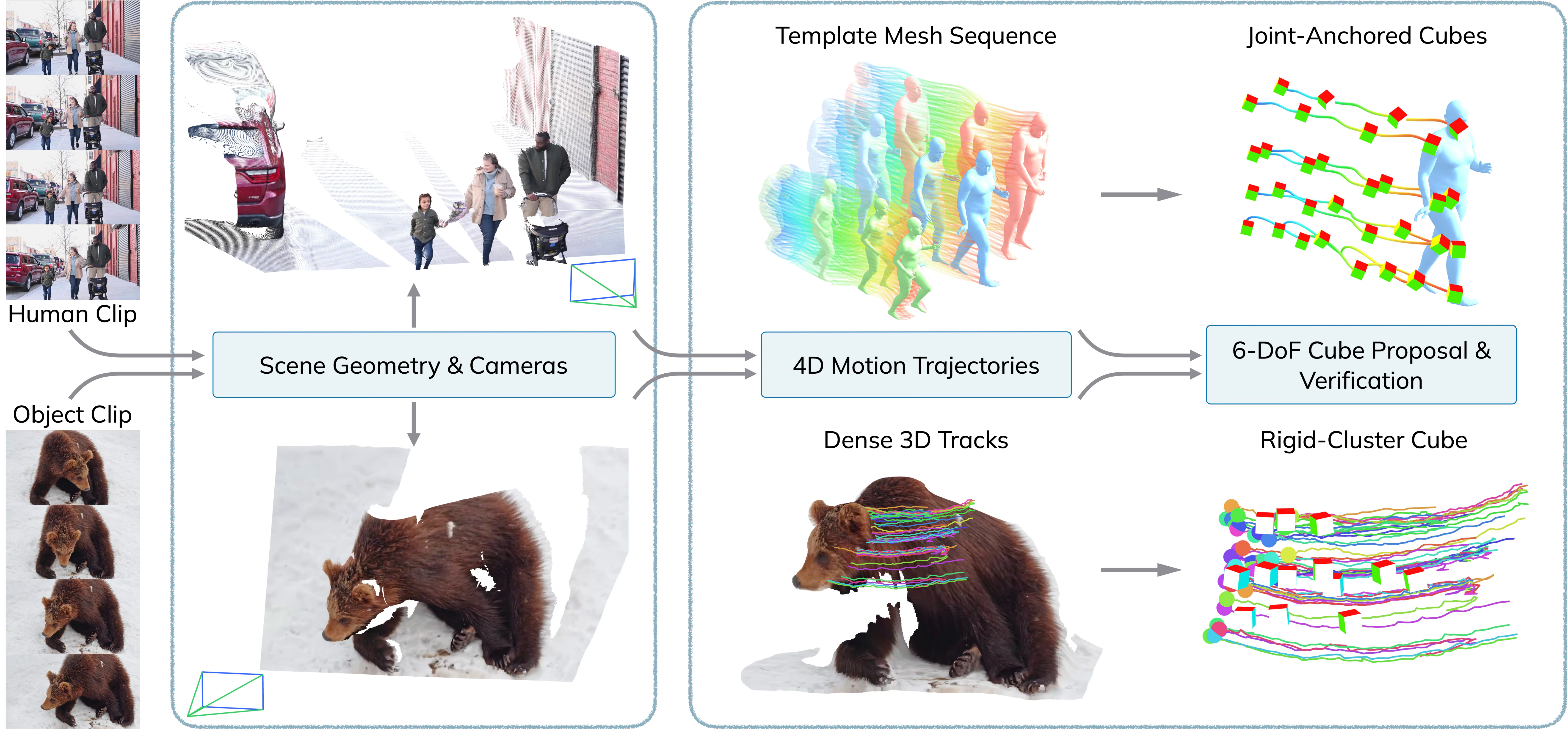}
  \vspace{-1.5em}
  \caption{\textbf{\method Data Curation.} Every clip is first reconstructed into scene geometry and camera motion. The motion of the clip is then recovered as a template mesh sequence for people and as dense 3D tracks for objects. Anchor proposal groups this motion into local rigid parts, at the joints of the mesh and at clusters of tracks that move as one rigid body, and estimates a 6-DoF trajectory for each part, and verification keeps only the trajectories that are reliable. The whole process runs automatically at scale without any human specification. This yields 6-DoF supervision for the video model from real-world clips alone, without any synthetic or domain-specific data.}
  \label{fig:pipeline}
  \vspace{-1em}
\end{figure}

Our pipeline annotates general real-world video clips with 6-DoF trajectories at scale.
As shown in Figure~\ref{fig:pipeline}, it reconstructs the scene geometry and cameras of a clip, proposes local rigid anchors on its 3D trajectories, estimates their rotation and verifies every candidate, all without manual intervention.

\paragraph{Scene Geometry and Cameras.}
Given a real-world video clip of $T$ frames, \pixx{}~\citep{pi3} estimates per-frame depth, intrinsics $\mK_t$ and camera poses, which lift every pixel to a 3D point in world coordinates.
Since the motion that matters for editing happens on foreground subjects, we apply detection and segmentation models~\citep{groundingdino,sam2} to separate the foreground from the background as a prefilter.
The foreground points form the set $\mathcal{P}$ on which motion is measured, and the background points keep a static position and orientation.

\paragraph{Local Rigid Anchor Proposal.}
The scene motion is represented by the 3D trajectories $\vx_i(t)$ of the points $i \in \mathcal{P}$: the vertices of a template mesh sequence~\citep{sam3dbody} for people, and dense 3D tracks~\citep{spatialtrackerv2} for animals and other objects without a template.
An anchor is a local rigid part $\mathcal{A}_k \subset \mathcal{P}$, a set of points whose mutual distances stay constant over a window $\mathcal{W}_k$, and its 6-DoF trajectory is
\begin{equation}
  c_k = \bigl\{(\vp_t, \mR_t)\bigr\}_{t\in\mathcal{W}_k},
  \qquad \vp_t \in \mathbb{R}^3, \quad \mR_t \in \SOthree ,
  \label{eq:traj}
\end{equation}
with $\vp_t$ the centroid of the anchor at frame $t$ and $\mR_t$ its rotation.
For people, an anchor is the vertices around a body joint of the template.
For objects, an anchor is grown from a seed: a track $a$ that moves far and smoothly, together with the neighbouring tracks that keep a constant distance to it.
How constant the distance $d_i(t) = \norm{\vx_i(t) - \vx_a(t)}$ stays over time is measured by
\begin{equation}
  \alpha_i = \frac{\stdop_t\, d_i(t)}{\meanop_t\, d_i(t)} ,
  \label{eq:affinity}
\end{equation}
and the neighbours with the lowest $\alpha_i$ form the anchor together with $a$.

\paragraph{Rotation Estimation.}
The rotation of an anchor at frame $t$ is the rotation that best aligns its points at the first frame $t_0$ of $\mathcal{W}_k$ with its points at frame $t$, each set centred on its centroid,
\begin{equation}
  \mR_t = \argmin_{\mR \in \SOthree} \sum_{i \in \mathcal{A}_k} \bigl\lVert \mR\,(\vx_i(t_0) - \vp_{t_0}) - (\vx_i(t) - \vp_t) \bigr\rVert^2 ,
  \label{eq:kabsch}
\end{equation}
and it has a closed-form solution~\citep{kabsch}.
Points that do not move with the part, from tracking errors or from a neighbouring part, would bias this fit, so the points with the largest residuals are discarded and the fit is repeated~\citep{chetverikov2005trimmedicp}.

\paragraph{Verification.}
Verification tests every candidate anchor and keeps only those whose trajectory is reliable, since ~\eqref{eq:kabsch} returns a rotation for any point set, rigid or not.
An anchor is kept when its fit is good, with a residual small relative to its size, its motion is informative, with a noticeable rotation and the part in frame, and its background is static, so that the rotation is the part's and not the camera's.
Object anchors, whose points come from a tracker rather than a template, must in addition reproject onto the observed tracks, be reproduced when re-selected on half of the frames and scored on the other half, be non-planar, and rotate coherently and several times more than the static background.
The accepted trajectories $\{c_k\}$ are the output of the pipeline (Figure~\ref{fig:pipeline}, right).
\rev{We show in Section~\ref{sec:exp_ablation} that the full anchor method gives the lowest rotation error against ground truth.}

\subsection{Cube-Conditioned Generation}
\label{sec:model}

\begin{figure}[t]
  \centering
  \includegraphics[width=\linewidth]{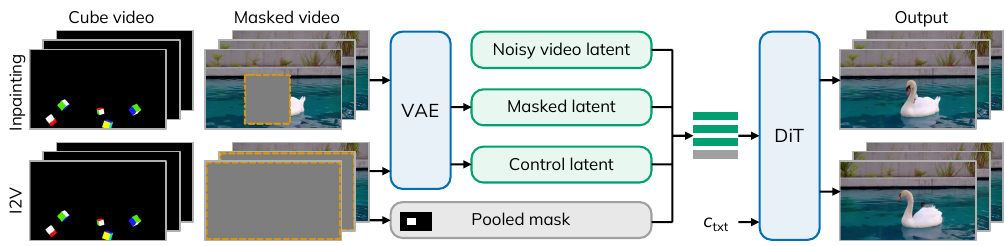}
  \vspace{-1em}
  \caption{\textbf{Video Model Training.} The cube video and the masked clip are encoded by the frozen video VAE, concatenated with the downsampled mask and the noisy latent along the channel axis, and fed to the DiT, which is also conditioned on the text embedding $c_{\text{txt}}$. The two regimes differ only in the mask: inpainting (top) masks a region over part of the clip and regenerates it, while image-to-video (bottom) masks every frame but the first and generates the whole clip.}
  \label{fig:model}
  \vspace{-1em}
\end{figure}

\paragraph{Rotating Cubes.}
Given the accepted trajectories, each $c_k$ is rendered with the clip's intrinsics as a solid cube centred at $\vp_t$ and oriented by $\mR_t$, with six distinctly coloured faces rendered in screen space, so a change of the visible faces is the measured rotation.
As shown in Figure~\ref{fig:teaser}, the cube thus encodes an orientation that a point or a track does not express, and a sparse set of cubes specifies complex non-rigid motion.
\rev{The model sees the control through the frozen video VAE, so a good representation should keep the orientation readable after VAE encoding.
The six-coloured cube preserves orientation best among the four representations we compare in Section~\ref{sec:exp_ablation}.}

\paragraph{Video Model Training.}
Figure~\ref{fig:model} shows our training architecture.
The pretrained video VAE~\citep{wan} encodes the source clip, the rendered cube video and the masked clip into latents $\vz$, $\vz^{c}$ and $\vz^{m}$, and the transformer receives these latents together
\begin{equation}
  \vu_\tau = \bigl[\, \vz_\tau,\; \vz^{c},\; \bar{\vm},\; \vz^{m} \,\bigr]
  \label{eq:concat}
\end{equation}
with the noised latent $\vz_\tau$ and the downsampled mask $\bar{\vm}$.
The transformer is fine-tuned with flow matching~\citep{lipman2023flow} on $\vz_\tau = (1-\sigma_\tau)\,\vz + \sigma_\tau \veps$ to predict $\veps - \vz$.
Cube videos and masks are rendered on the fly from random subsets of cubes, and the prompt is dropped for 50\% of the samples and the cube video for 10\%, to enable classifier-free guidance.

\paragraph{Motion Editing.}
We build an editing interface, shown in Figure~\ref{fig:gui}.
Given an image or a clip, the pipeline first recovers its scene geometry, and for a clip also its tracks and proposed cubes, so that a cube placed on the image lands on a surface point and starts from the measured motion.
The user places cubes with a click and keyframes their translation and rotation.
The interface renders the cubes and the mask as in training and passes them to the model for inference.

\section{Experiments}
\label{sec:experiments}
\setcounter{topnumber}{1} %

\begin{figure}[t]
  \centering
  \includegraphics[width=\linewidth]{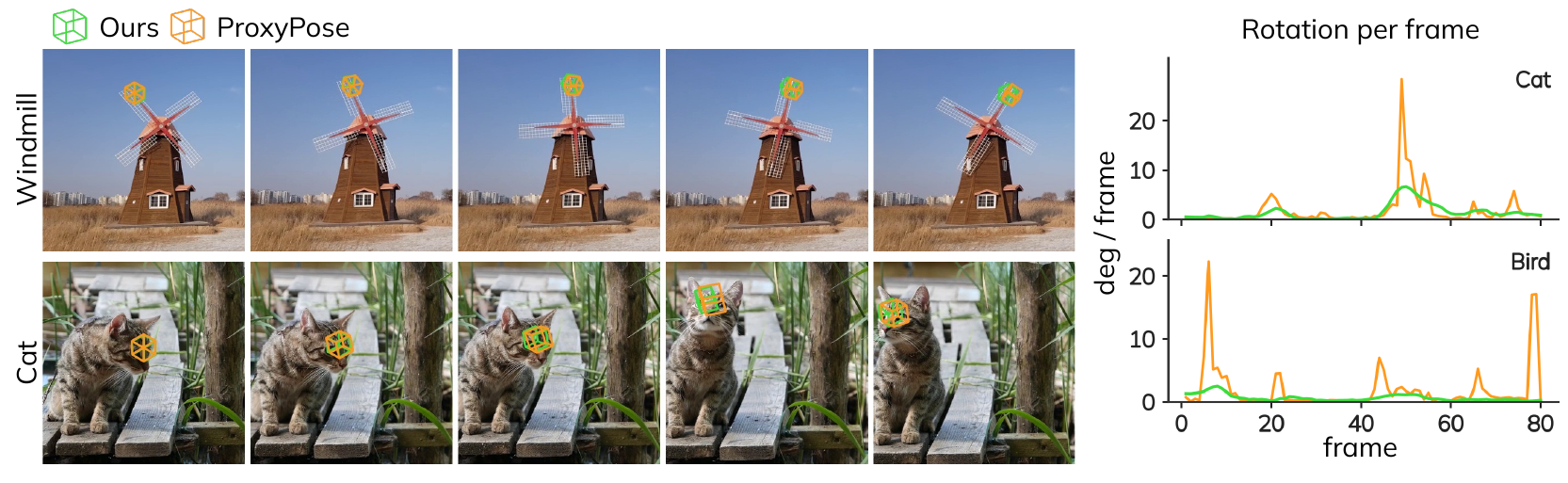}
  \vspace{-1em}
  \caption{\textbf{Comparison with ProxyPose.} Left: our cube in green and the cube ProxyPose tracks for the same query point in orange, drawn at the same size on the same frames. Right: rotation between consecutive frames for two clips. ProxyPose spikes where its tracker slips, while ours stays smooth.}
  \label{fig:proxypose}
  \vspace{-1em}
\end{figure}

\rev{In Section~\ref{sec:exp_proxypose}, we evaluate our annotation pipeline.
In Section~\ref{sec:exp_baselines}, we evaluate the generated videos on spatial accuracy and visual quality against baselines.
In Section~\ref{sec:exp_ablation}, we ablate our design choices.
We first introduce the experimental setup.}

\paragraph{Training.}
We fine-tune Wan2.2-Fun-A14B-Control~\citep{wan} on 150k curated real-world clips, balanced across subject categories such as people, animals, vehicles and objects, with cube videos and holes rendered on the fly.
We fine-tune all parameters of both experts except the reference-image projection.
Training runs on 81-frame clips, first for one epoch at 240p and then at 720p, with AdamW at a learning rate of $10^{-5}$ and a batch size of 16, and takes about 10 days per model on H200 GPUs.
At inference, the model samples 30 steps at 1248$\times$720.

\paragraph{Baselines.}
We compare with publicly available methods.
VACE~\citep{jiang2025vace} is a general video editing model that we drive with the subject's per-frame 2D box, so it receives the position and extent of the subject but no orientation or depth.
Diffusion as Shader (DaS)~\citep{das} controls motion with a dense tracking video, which we render from the 3D tracks our cubes are built from, and supports image-to-video only.
3DTrajMaster~\citep{3dtrajmaster} takes the 6-DoF pose of the subject's cube in the camera frame with the caption.
It controls a subject as one rigid pose per frame, whereas our control is point-based, with several cubes on the parts of a subject, and it supports text-to-video only, so we compare with it qualitatively.
\rev{We also compare with two recent open-source motion-control methods.
Wan-Move~\citep{wanmove} is built on Wan~2.1 14B.
Time-to-Move (TTM)~\citep{ttm} is training-free, and we run it on Wan~2.2 14B, the model \method builds on.
Neither model supports inpainting, so we test them in the image-to-video setting.}
Every method is run on the same real test clips, covering people, animals, vehicles and rigid objects, in each setting it supports.
Further experimental details are given in Appendix~\ref{sec:appendix_setup}.

\paragraph{Metrics.}
We measure how closely the generated subject follows its cubes by its position error.
The position error tracks each cube's anchor on the generated video with CoTracker3~\citep{karaev2024cotracker3} and measures its distance to the cube's projected centre, reported as the median in pixels and as the fraction of frames within 32 pixels.
We report PSNR, SSIM and LPIPS~\citep{zhang2018unreasonable} inside the generated region, and FVD~\citep{unterthiner2018towards} against the source videos.
\rev{For rotation, we run our annotation pipeline on the generated video and compare the recovered rotations with those of the source video, which gives a rotation error in degrees.
Rotation following is also evaluated qualitatively and in the user study.}

\subsection{Annotation versus ProxyPose}
\label{sec:exp_proxypose}

ProxyPose treats 6-DoF pose estimation as a video-to-video task: the user labels a query point on the first frame, a video diffusion model generates a video of a coloured proxy cube at that point, and tracking the cube gives the pose.
We run its 14B model on 60 query points from 20 test clips of diverse categories, and compare its pose with the cube our pipeline produces for the same point.
ProxyPose falls behind in three respects.
(1) Reliability: ProxyPose fails when the proxy cannot be detected in the first frame of its generated video, which happens for query points near the frame border and for proxies the diffusion model draws poorly, and 5\% of the runs return no pose, whereas our pipeline computes the cube from geometry and has no such failure.
(2) Cost: ProxyPose runs a 50-step video diffusion once per query point, 962 seconds per point on one RTX Pro 6000 GPU, whereas our pipeline produces all cubes of a clip in one pass, 39 seconds per cube on the same device, about 25 times faster.
(3) Automation: ProxyPose requires the user to specify each query point, whereas our pipeline proposes the cubes itself and ranks them by rotation, so the informative ones are selected automatically.

\begin{table}[t!]
  \centering
  \caption{\textbf{Quantitative Baseline Comparisons.} \rev{Rotation: error in degrees between the rotation measured on the generated video and on the source video, for image-to-video.} Position: median distance in pixels between the tracked subject and its cubes. In-32: fraction of frames in which that distance is below 32 pixels. Tracking the source video with the same procedure gives a floor of about 10 pixels. PSNR, SSIM and LPIPS are computed inside the generated region: for image-to-video it is all frames except the conditioning frame, and for inpainting it is the masked region.}
  \label{tab:baselines}
  \vspace{0.5em}
  \footnotesize
  \setlength{\tabcolsep}{4.5pt}
  \renewcommand{\arraystretch}{1.06}
  \begin{tabular}{@{}lccccccc@{}}
    \toprule
    Method & \rev{Rotation $\downarrow$} & Position $\downarrow$ & In-32 $\uparrow$ & PSNR $\uparrow$ & SSIM $\uparrow$ & LPIPS $\downarrow$ & FVD $\downarrow$ \\
    \midrule
    \multicolumn{8}{@{}l}{\emph{Image-to-video}} \\
    VACE~\citep{jiang2025vace} & \rev{36.2} & 52.0 & 0.41 & 17.0 & 0.643 & 0.253 & 460.9 \\
    DaS~\citep{das} & \rev{23.6} & 29.2 & 0.67 & 20.8 & 0.758 & 0.153 & 353.0 \\
    \rev{Wan-Move~\citep{wanmove}} & \rev{16.7} & \rev{\textbf{13.7}} & \revx{\textbf{0.96}} & \rev{19.2} & \rev{0.715} & \rev{0.148} & \rev{349.6} \\
    \rev{TTM~\citep{ttm}} & \rev{32.9} & \rev{44.0} & \revx{0.48} & \rev{18.7} & \rev{0.707} & \rev{0.189} & \rev{432.8} \\
    \rowcolor{oursblue} \textbf{\method(ours)} & \rev{\textbf{13.2}} & 14.6 & 0.91 & \textbf{21.8} & \textbf{0.800} & \textbf{0.115} & \textbf{263.9} \\
    \midrule
    \multicolumn{8}{@{}l}{\emph{Inpainting}} \\
    VACE~\citep{jiang2025vace} & -- & 31.3 & 0.61 & 19.2 & 0.757 & 0.203 & 265.6 \\
    \rowcolor{oursblue} \textbf{\method(ours)} & -- & \textbf{13.8} & \textbf{0.94} & \textbf{21.5} & \textbf{0.811} & \textbf{0.135} & \textbf{190.9} \\
    \bottomrule
  \end{tabular}
  \vspace{-1em}
\end{table}

\begin{figure}[t]
  \centering
  \includegraphics[width=\linewidth]{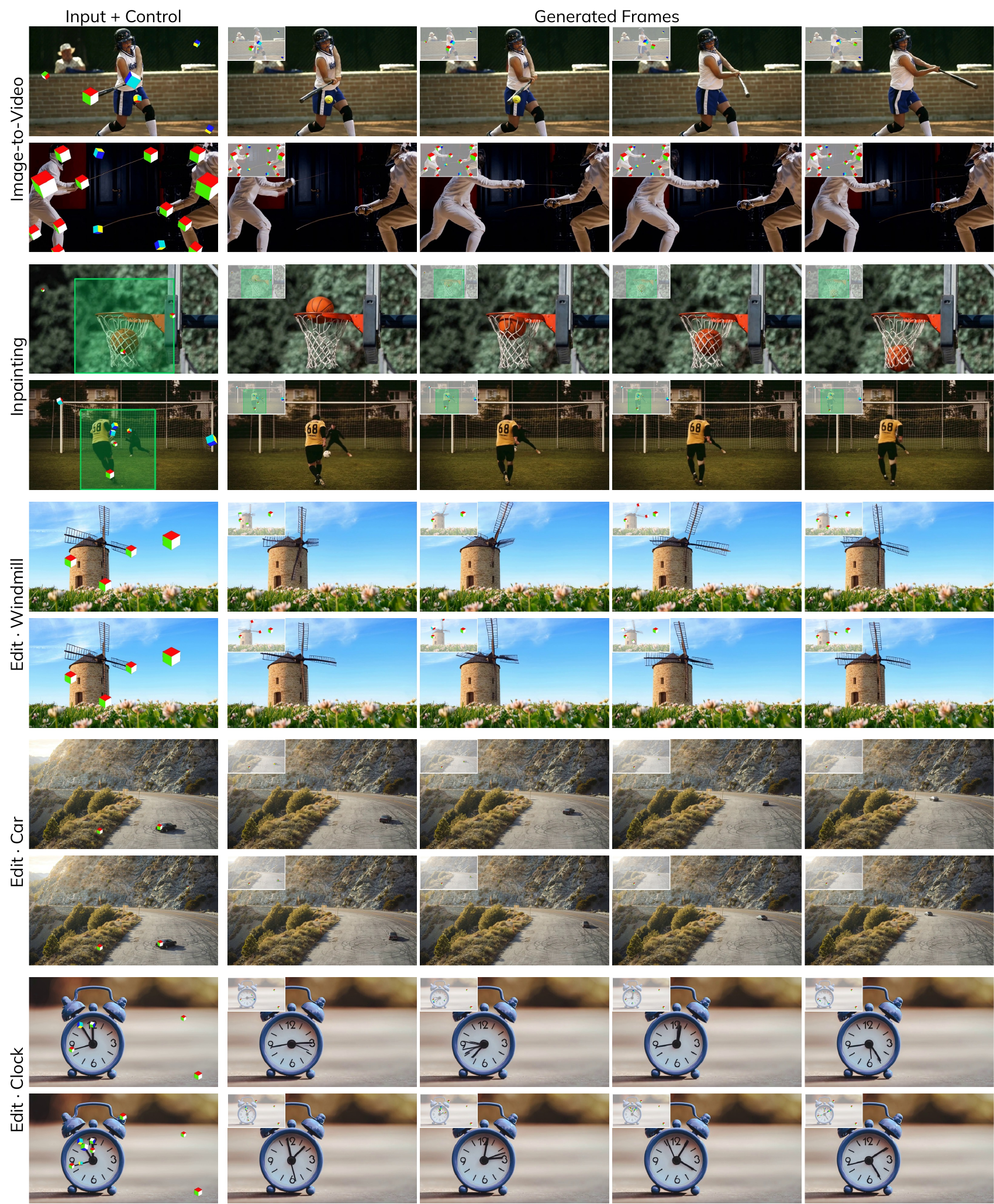}
  \caption{\textbf{Editing Results.} Left: the input frame with the user's cubes. Right: generated frames with the cube condition inset. Top: image-to-video. Middle: inpainting, where the green region is regenerated. Bottom: one frame and one prompt edited with two cube trajectories.}
  \label{fig:qualitative}
  \vspace{-1em}
\end{figure}

On the 57 points where both methods return a pose, the two estimates are consistent, with a median disagreement of 10 degrees in rotation and 10 pixels in position, and Figure~\ref{fig:proxypose} and Figure~\ref{fig:proxypose_supp} show examples.
Notably, the two differ in smoothness. The per-frame rotation of ProxyPose jumps by more than 15 degrees in 14\% of the runs, whereas ours does not, and its frame-to-frame variation is four times larger, as the right panel of Figure~\ref{fig:proxypose} shows.
See our \website for video results.

\begin{figure}[t]
  \centering
  \includegraphics[width=\linewidth]{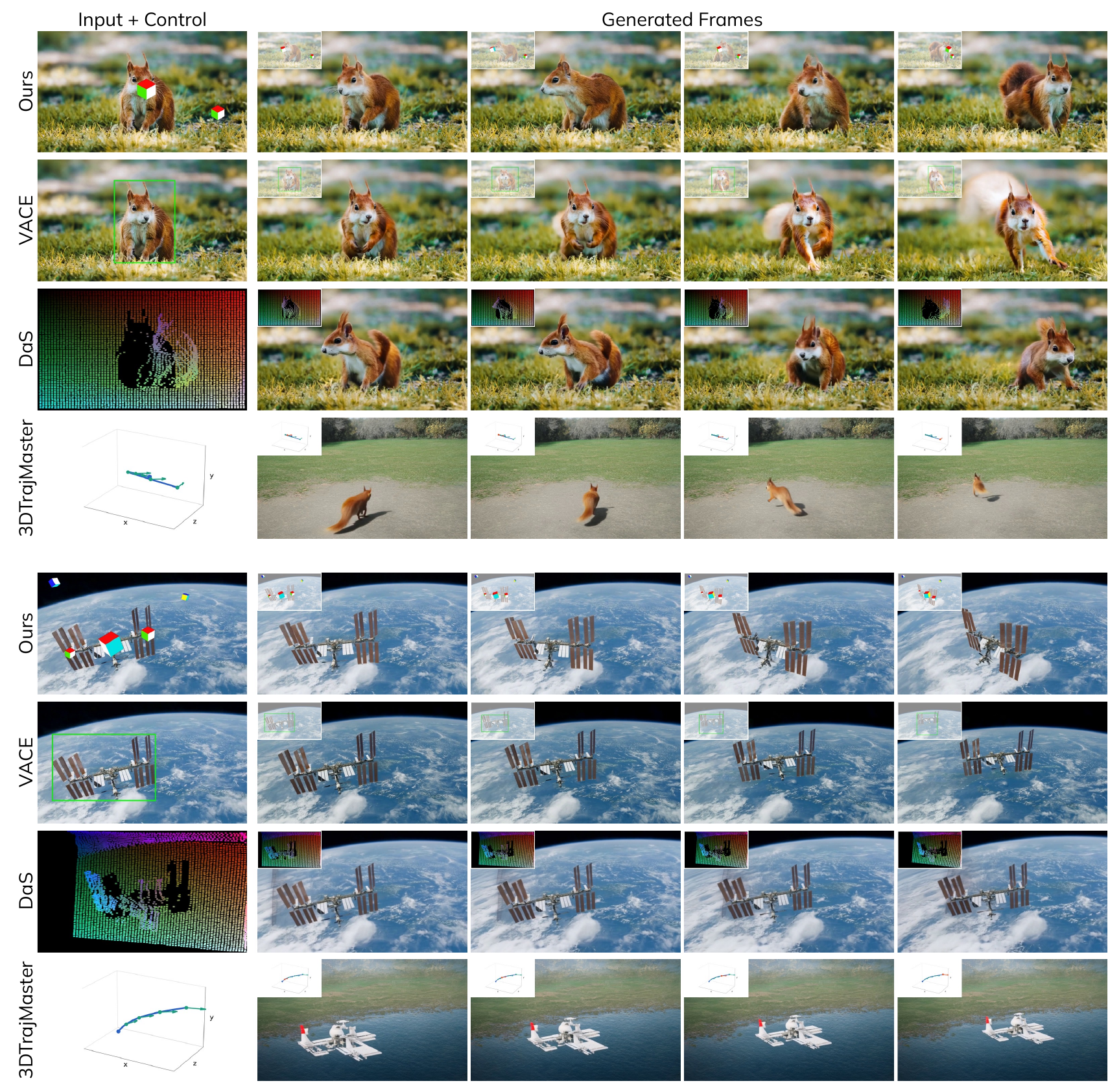}
  \vspace{-1em}
  \caption{\textbf{Qualitative Comparison with Baselines.} All methods start from the same first frame. Each row shows the method's input and control, then generated frames with the control inset. Top: a squirrel turns its head and body. Bottom: a space station turns while drifting across the frame.}
  \label{fig:baselines}
  \vspace{-2em}
\end{figure}

\subsection{Generation Results and Baseline Comparisons}
\label{sec:exp_baselines}

Our model provides general 6-DoF motion control across diverse categories, covering people, animals and rigid objects.
Figure~\ref{fig:qualitative} shows edits made in the interface of Appendix~\ref{sec:appendix_gui}, and the last six rows edit the same scene with two different motions.
Only the cubes change, and the motion changes with them: the windmill reverses direction, the car takes a different line through the turnout, and the clock hands advance by a different amount.
See our \website for video results.

\begin{figure}[t]
  \centering
  \includegraphics[width=\linewidth]{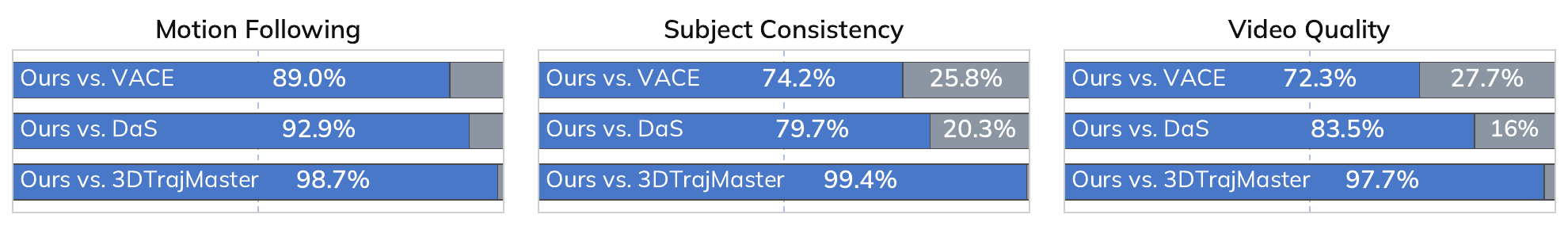}
  \vspace{-2em}
  \caption{\textbf{2AFC User Study.} Share of comparisons in which our result (blue) or the baseline (grey) is preferred. 30 participants each judged 48 video pairs. The evaluated dimensions are motion following, subject consistency and overall quality.}
  \label{fig:userstudy}
  \vspace{-1em}
\end{figure}

Table~\ref{tab:baselines} compares the methods on generation quality with objective metrics.
In both settings our model keeps the subject \rev{close} to its cubes, about 14 pixels against a floor of 10, while the error of DaS and VACE is two to four times larger\rev{.}
\rev{\method has the lowest rotation error and the best visual quality of all methods, and its position error is comparable to that of Wan-Move and much lower than that of the other baselines.}
Since objective metrics do not fully reflect generation quality and motion following, and human judgement remains the more reliable measure of generated video, we also report a human evaluation in Figure~\ref{fig:userstudy}.
We evaluate three dimensions: motion following, whether the video follows the specified motion, subject consistency, whether the edited subject keeps its identity and shape, and overall quality.
The human study shows that our result is preferred over \rev{VACE, DaS and 3DTrajMaster} on all three dimensions by a wide margin.
The lead is largest on motion following, and smallest on subject consistency against VACE, which edits inside a box and leaves the rest of the frame untouched.
The protocol is described in Appendix~\ref{sec:appendix_userstudy}.
Figure~\ref{fig:baselines} shows a qualitative comparison with the baselines.
Our model follows both the path and the turn of the subject.
VACE keeps the subject inside its box but loses its shape and orientation, DaS follows the tracks but deforms the subject, and 3DTrajMaster generates the scene purely from text, and its visual quality is lower comparing to our method and other baselines.

\subsection{Ablation \rev{Studies}}
\label{sec:exp_ablation}

\paragraph{\rev{Control Representation.}}
\rev{The control is rendered as a video and encoded by the same frozen video VAE as the source clip.
We render the conditioning cubes of the evaluation set in four representations, pass them through the video VAE, and recover the rotation from the decoded video.
Table~\ref{tab:repr} shows that the six-coloured cube preserves orientation best.
A single-colour cube is ambiguous under symmetric rotations, which raises its error, and a blob carries no orientation at all.}

\paragraph{\rev{Anchor Method.}}
\rev{To see how much each step of our anchor method contributes, we compare the estimated rotations with ground truth.
Real videos have no rotation ground truth, so we use 120 synthetic human motion clips rendered in Unreal Engine, which provide exact mesh ground truth.
Starting from a random-anchor baseline, we add our components one by one (Table~\ref{tab:anchor}).
The full pipeline has the lowest error.
Row 3 is higher than row 2 because the motion-based proposal selects anchors that rotate more, and larger rotations give larger errors.
Verification then removes the unreliable anchors and lowers the error from 19.5 to 15.6 degrees.}

\begin{table}[H]
  \centering
  \color{revcolor}
  \caption{\textbf{Ablation on Control Representation.} Rotation error in degrees after VAE encoding.}
  \label{tab:repr}
  \vspace{0.5em}
  \footnotesize
  \setlength{\tabcolsep}{5pt}
  \begin{tabular}{@{}lcccc@{}}
    \toprule
    & Six-coloured cube (ours) & Three coloured axes & Single-colour cube & Position-only blob \\
    \midrule
    Rotation error $\downarrow$ & \textbf{0.84} & 1.98 & 2.92 & 29.04 \\
    \bottomrule
  \end{tabular}

  \vspace{1.6em}
  \normalsize
  \caption{\textbf{Ablation on the Anchor Method.} Rotation error in degrees on 120 synthetic clips.}
  \label{tab:anchor}
  \vspace{0.5em}
  \footnotesize
  \begin{tabular}{@{}lc@{}}
    \toprule
    Variant & Rotation error $\downarrow$ \\
    \midrule
    1. Baseline (random anchors, plain rotation fit) & 21.2 \\
    2. + Robust rotation fit & 16.9 \\
    3. + Motion-based anchor proposal & 19.5 \\
    4. + Anchor verification (full pipeline) & \textbf{15.6} \\
    \bottomrule
  \end{tabular}
\end{table}

\begin{wraptable}[13]{r}{0.58\linewidth}
  \vspace{-12pt}
  \centering
  \caption{\textbf{Ablation on Cubes Density.} Four ways of choosing the cubes a clip receives, from sparse to dense, everything else fixed. Cubes: average per clip.}
  \label{tab:ablation_density}
  \vspace{0.3em}
  \footnotesize
  \setlength{\tabcolsep}{4pt}
  \renewcommand{\arraystretch}{1.1}
  \begin{tabular}{@{}lccccc@{}}
    \toprule
    & & \multicolumn{2}{c}{Image-to-video} & \multicolumn{2}{c}{Inpainting} \\
    \cmidrule(lr){3-4}\cmidrule(l){5-6}
    Cube selection & Cubes & Pos.\ $\downarrow$ & FVD $\downarrow$ & Pos.\ $\downarrow$ & FVD $\downarrow$ \\
    \midrule
    Training draw & 6.5 & 15.3 & 263.6 & 13.7 & 188.7 \\
    Random draw & 10.7 & 14.7 & 255.3 & 13.6 & 198.1 \\
    Evaluation draw & 12.2 & 14.6 & 263.9 & 13.8 & 190.9 \\
    All verified cubes & 16.2 & 15.1 & 255.9 & 13.8 & 193.6 \\
    \bottomrule
  \end{tabular}
\end{wraptable}

\paragraph{\rev{Control Density.}}
A user places only a few cubes on a subject, so the model must follow a sparse control as well as a dense one.
This ablation tests whether the results depend on how many cubes the model is given.
Training draws one to ten cubes per subject, and the evaluation in Table~\ref{tab:baselines} uses a denser draw.
Table~\ref{tab:ablation_density} repeats the evaluation with the training draw, a random draw, and every verified cube, from about 6 to 16 cubes per clip.
Across the four settings the position error varies by at most 0.7 pixels in image-to-video and 0.2 pixels in inpainting, and FVD by at most nine points, while DaS and VACE sit at 29.2 and 52.0 pixels.
The model follows whatever cubes it is given, sparse or dense, which is what makes a handful of user-placed cubes sufficient.

\section{Conclusion}
\label{sec:conclusion}
We presented \method, a framework that learns 6-DoF motion control from real-world video alone.
Its pipeline recovers the 6-DoF trajectories of local rigid parts of people and objects from ordinary clips, verifies them, and renders them as rotating cubes, a sparse control that carries orientation.
A video diffusion model trained on these cubes follows both the position and the rotation a user specifies, in image-to-video generation and in inpainting-based editing, \rev{with lower rotation error than prior motion controls and} a clear preference in human evaluation.
The pipeline keeps only parts that move rigidly and therefore discards many object clips, and the control does not yet cover camera motion.
Extending the annotation to non-rigid motion and adding camera control on top of the same cubes are directions for future work.

\newpage %
\subsubsection*{Acknowledgments}
We thank Henry Castelblanco, Zizhang Li, Jinqi Xiao and Zhan Xu for their helpful discussions, and Jian~Ren and Ritwik~Kumar for their support of this project.

\vspace{-0.5em}
\subsubsection*{AI Use Statement}
We used AI tools to help implement our codebase, process experimental results and caption and filter the training data.
We have not used them to design the method or the experiments or to interpret the results.
Additionally, we used them to help with rendering, polish the writing and check it for errors.
We have reviewed all AI-assisted work and take responsibility for the final content of this work.

\vspace{-0.5em}
\subsubsection*{Ethics Statement}
Our models are trained on publicly available video datasets, and some of the clips contain people.
We filter these clips before training to remove sensitive content.
The data are used only to train and evaluate our models.
The user study collected anonymous preference judgements.

\vspace{-0.5em}
\subsubsection*{Reproducibility Statement}
Sections~\ref{sec:method} and~\ref{sec:experiments} and Appendices~\ref{sec:appendix_data} and~\ref{sec:appendix_setup} describe the pipeline, the model, the training and the evaluation.
See our code for implementation details.

\bibliography{iclr2027_conference}
\bibliographystyle{iclr2027_conference}

\clearpage
\appendix
\setcounter{topnumber}{2} %
\section{Additional Visual Results}
\label{sec:appendix_visual}
\label{sec:appendix_proxypose}
\begin{figure}[h]
  \centering
  \includegraphics[width=\linewidth]{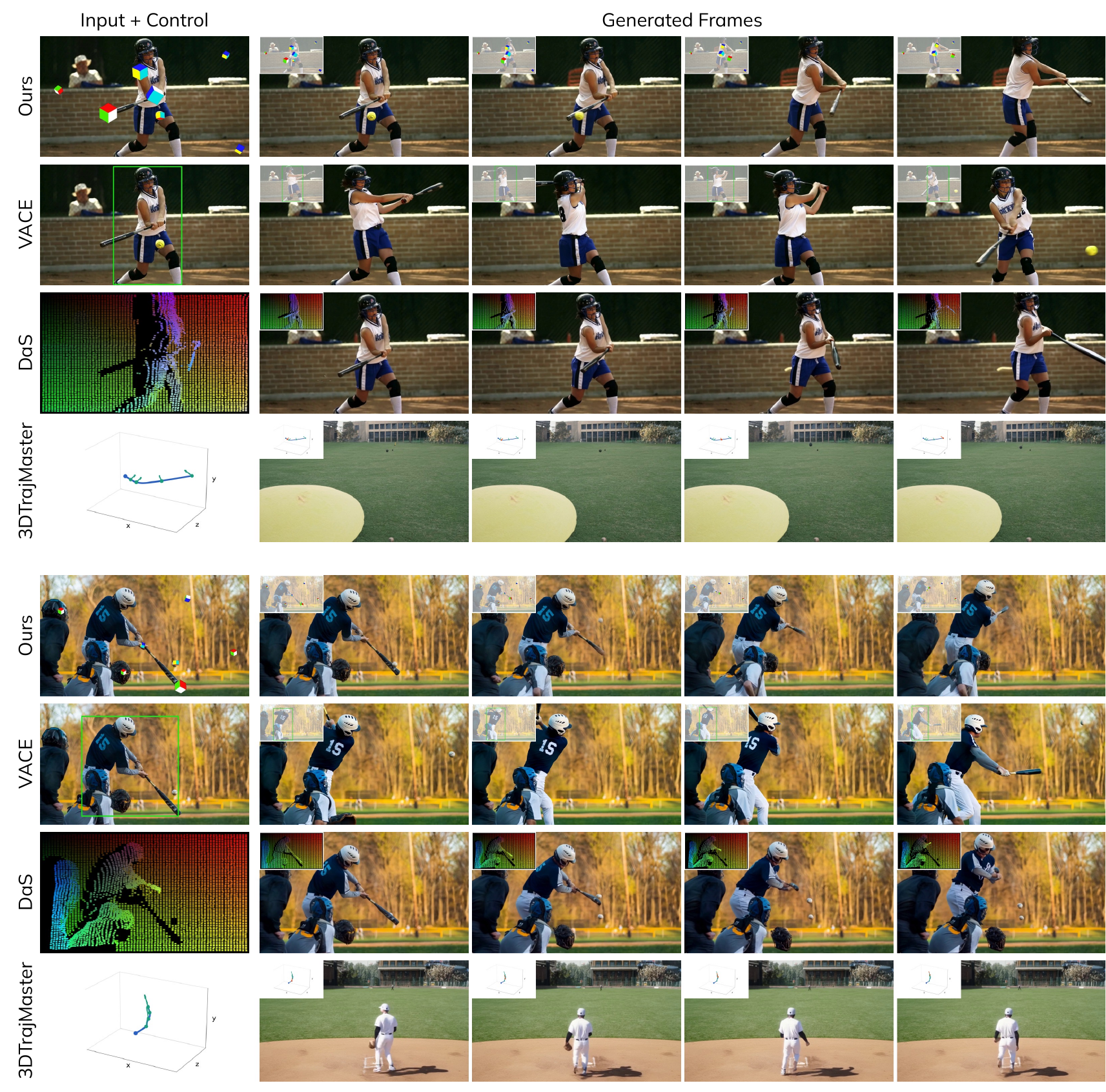}
  \caption{\textbf{Baseline Comparisons.} Samples: Batters.}
  \label{fig:baselines_supp1}
\end{figure}

\begin{figure}[h]
  \centering
  \includegraphics[width=\linewidth]{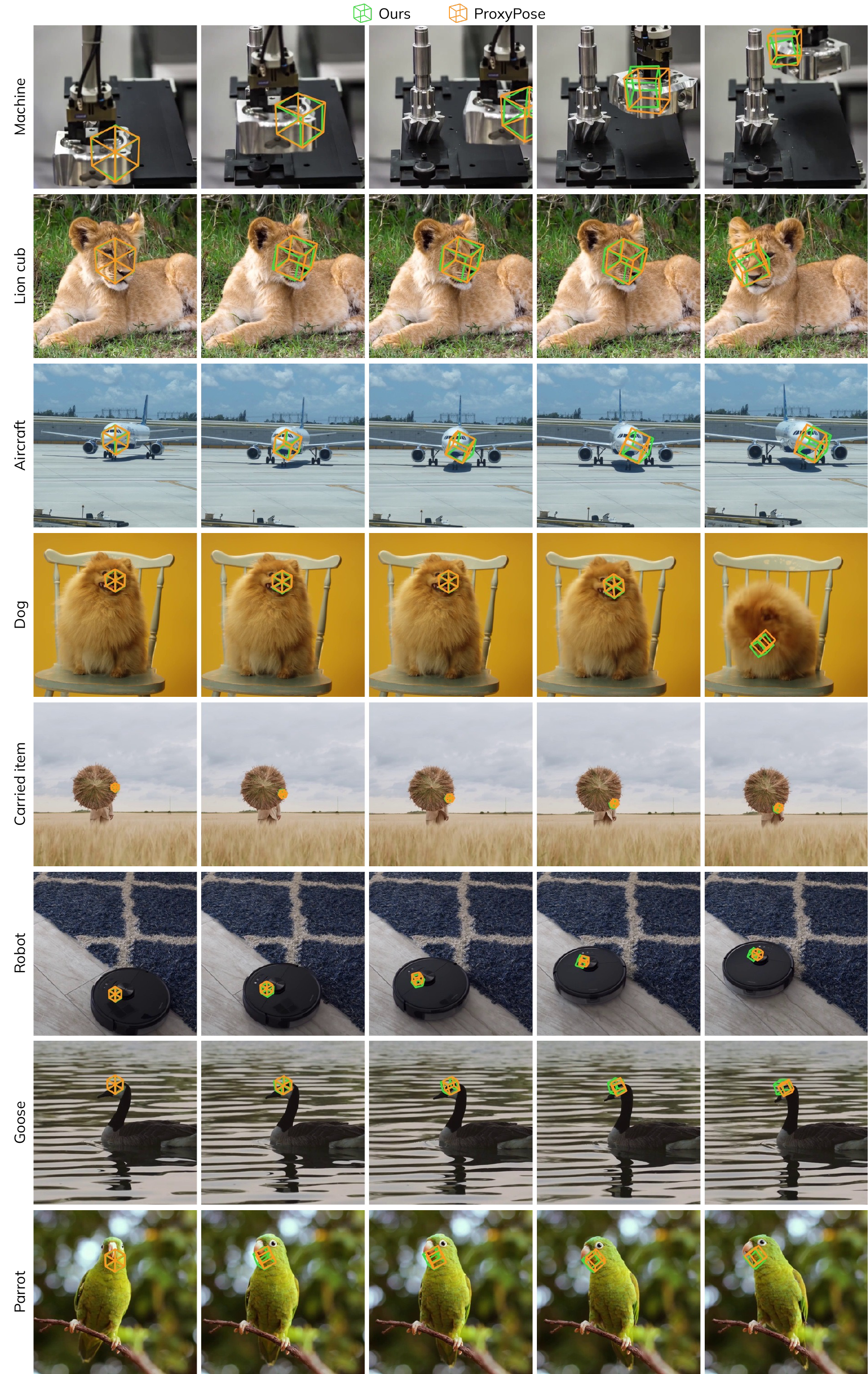}
  \caption{\textbf{More Comparisons with ProxyPose.} Further query points, our cube in green and ProxyPose in orange on the same frames.}
  \label{fig:proxypose_supp}
\end{figure}

\begin{figure}[h]
  \centering
  \includegraphics[width=\linewidth]{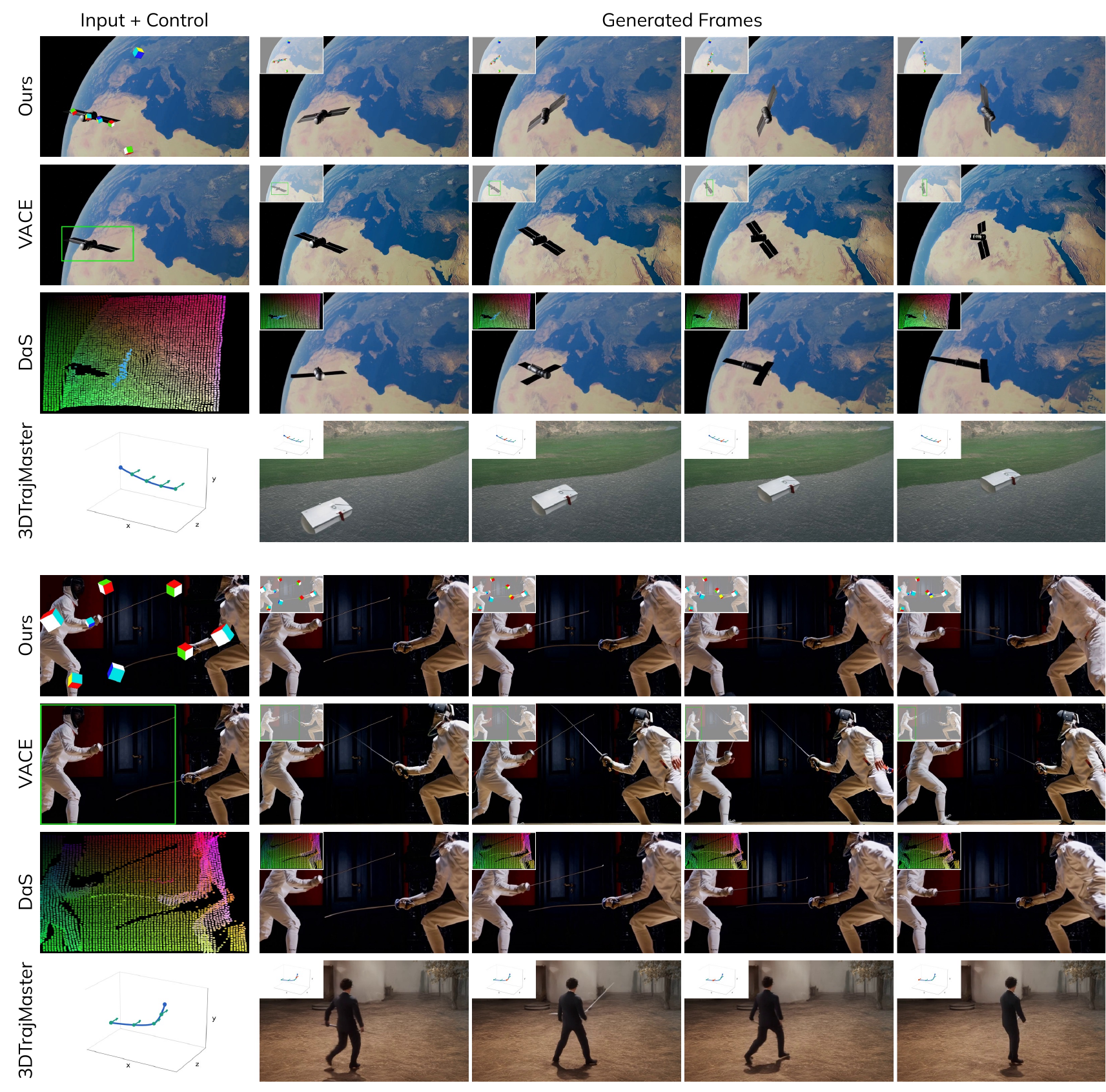}
  \caption{\textbf{Baseline Comparisons.} Samples: Space Station, Fencer.}
  \label{fig:baselines_supp2}
\end{figure}

We refer the reader to our \website for videos.
Figures~\ref{fig:baselines_supp1} and~\ref{fig:baselines_supp2} show the baseline comparison on four more edits, two batters, a space station and a fencer, with every method starting from the same first frame and given the same motion.
Figure~\ref{fig:proxypose_supp} extends the ProxyPose comparison of Figure~\ref{fig:proxypose} to further query points on rigid parts and animals.

{\color{revcolor}
\section{Rotation Following against Baselines}
\label{sec:appendix_rotonly}

This experiment shows how well each method follows the requested rotation, separately from how well it follows position.
In real videos, rotation and position usually change together, so we build cases in which the cube stays at the same position and only its rotation changes.

\paragraph{Test Cases.}
We generate 10 images with a commercial image model and use them as first frames.
The requested turns are up to 90 degrees.
Each baseline receives the same motion in its own control format.
Wan-Move receives point tracks sampled on the cube and moved with it, and TTM receives the subject cut out of the first frame and moved with the cube.
DaS receives 3D points of the subject moved rigidly with the cube, and VACE receives the 2D box of the subject.
A video counts as correct only if the subject turns in the requested direction by about the requested angle.
If the subject does not turn, turns too little or too much, or shows hallucinated motion, the video counts as a failure.
We judge each video by visual inspection, because whether the subject follows the requested rotation is clearly visible in these cases.
Every video and its verdict can be checked directly on our \website.

\paragraph{Results.}
Table~\ref{tab:rotonly} shows that \method follows the requested rotation in all 10 cases, while no baseline follows it in more than 5.

\begin{table}[h]
  \centering
  \color{revcolor}
  \caption{\textbf{Rotation Following.} Number of the 10 cases in which the subject follows the rotation.}
  \label{tab:rotonly}
  \vspace{0.5em}
  \footnotesize
  \begin{tabular}{@{}lccccc@{}}
    \toprule
     & VACE & DaS & Wan-Move & TTM & \textbf{\method(ours)} \\
    \midrule
    Correct cases & 1/10 & 2/10 & 5/10 & 5/10 & \textbf{10/10} \\
    \bottomrule
  \end{tabular}
\end{table}

\section{Position-Only versus Position-and-Orientation Control}
\label{sec:appendix_cubeblob}

To isolate the effect of orientation in the control, we train two models that differ only in the control signal and test them on the 10 cases of Appendix~\ref{sec:appendix_rotonly}.
One is conditioned on our cubes, which carry position and orientation, and the other on a blob at the same position, which carries no orientation.
Both start from the same public checkpoint, Wan2.2-Fun-A14B-Control, and use the same data and training settings, with 6{,}250 iterations at 240p followed by 1{,}000 iterations at 720p.
They are trained separately for this comparison with a shorter schedule, and are not the model of Table~\ref{tab:baselines}.
We test two versions of the control.
In the first, each subject is marked by one cube or one blob, the extremely sparse case of a single control signal, which our method supports.
In the second, we place two smaller cubes or blobs on the left and right parts of the subject, and they move rigidly with it.
With two points, even a position-only signal carries some rotation through their relative motion.
Table~\ref{tab:cubeblob} shows that with a single control signal, the cube model follows the rotation in all 10 cases and the blob model in none.
With two signals, the blob model follows it in only 5 cases, while the cube model still follows it in all 10, so the orientation in our control signal is what lets the model follow the requested rotation.
The videos are shown on our \website.

\begin{table}[h]
  \centering
  \color{revcolor}
  \caption{\textbf{Position-Only versus Position-and-Orientation Control.} Number of cases, out of 10, in which the generated subject follows the requested rotation.}
  \label{tab:cubeblob}
  \vspace{0.5em}
  \footnotesize
  \begin{tabular}{@{}lcc@{}}
    \toprule
    Variants & One signal & Two signals \\
    \midrule
    Cube (position-and-orientation) & \textbf{10/10} & \textbf{10/10} \\
    Blob (position-only) & 0/10 & 5/10 \\
    \bottomrule
  \end{tabular}
\end{table}

\section{Object-Level versus Part-Level Control}
\label{sec:appendix_objpart}

LooseControlVideo~\citep{bhat2026loosecontrolvideo} has not released code or model weights.
It detects and segments each object and fits one oriented 3D box to the whole object, so its training labels are object-level.
\method finds local rigid parts on real videos and verifies them, so one subject carries several cubes, each with its own rotation.
To compare object-level and part-level control within our own model, we build an object-level control from our part cubes.
In every frame, we fit one rigid motion to all part cubes of an object and move all of them with this single motion.
The parts can then no longer move relative to each other, as with one box per object, so we test on scenes where the parts move differently from the whole object.
For the clock, one rigid motion cannot give each hand its own rotation, and the generated hands spin erratically.
For the baseball scene, the ball starts right in front of the batter.
Object-level labels come from detecting and segmenting whole objects, and when two objects overlap like this, they can be merged into one object with a single box.
One rigid motion then drags the batter away with the ball, and the body breaks apart.
For fencing, one rigid motion per fencer leaves no stepping motion, so the fencer slides forward and the model hallucinates an extra leg.
Our part-level cubes do not show these failures.
}

\section{Curated Data}
\label{sec:appendix_data}

\begin{figure}[h]
  \centering
  \includegraphics[width=\linewidth]{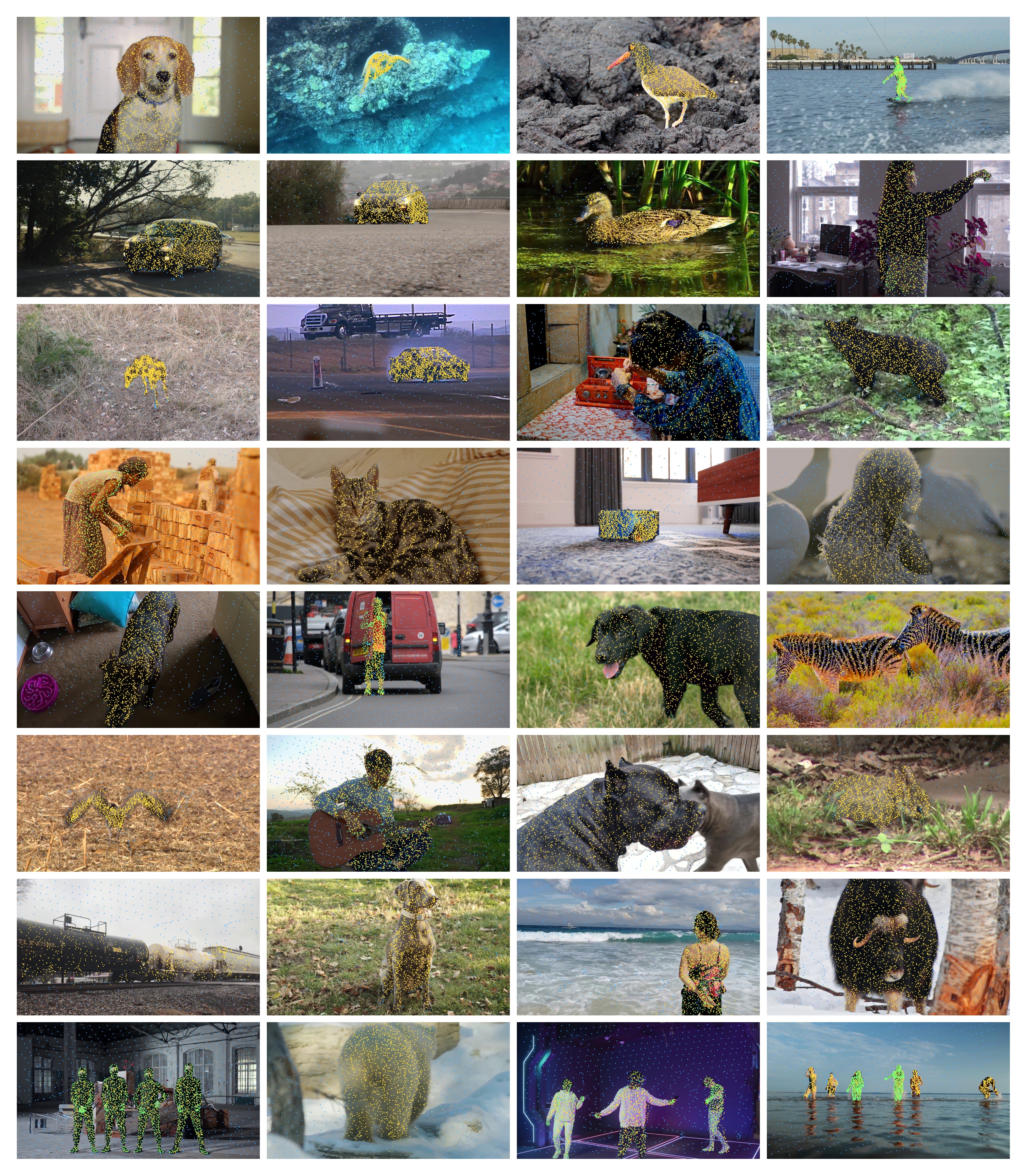}
  \caption{\textbf{Curated Real-World Data.} Human clips carry recovered mesh trajectories, object clips (animals, vehicles) dense 3D tracks. Yellow points are foreground trajectories, blue points are background, and green points are the recovered body mesh.}
  \label{fig:gallery}
\end{figure}

We build the training corpus from publicly available video datasets in four stages.
(i)~A vision-language model captions and labels every clip.
(ii)~We discard clips that are unsuitable for training.
(iii)~We define categories spanning humans, animals, vehicles, and other objects, and select candidate clips for each from the captions.
(iv)~We remove near-duplicates and keep the candidates that best match their category.

As shown in Figure~\ref{fig:gallery}, the final corpus covers people, animals, vehicles and other objects, with mesh trajectories on the human clips and dense 3D tracks on the object clips.

\rev{\paragraph{Sources and Split.}
The training and evaluation clips come from public video datasets, together with other publicly available videos that we collected.
Before training, we randomly hold out 5k curated clips, which are never used for training.
Clips from the same source video are not split between the two sets.
The test clips are drawn at random from this held-out set.
We evaluate on a subset of 128 clips because inference with the Wan~2.2 14B model is costly, and every method has to be run on every clip.}

\section{Editing Interface}
\label{sec:appendix_gui}
\begin{figure}[!htb]
  \centering
  \includegraphics[width=\linewidth]{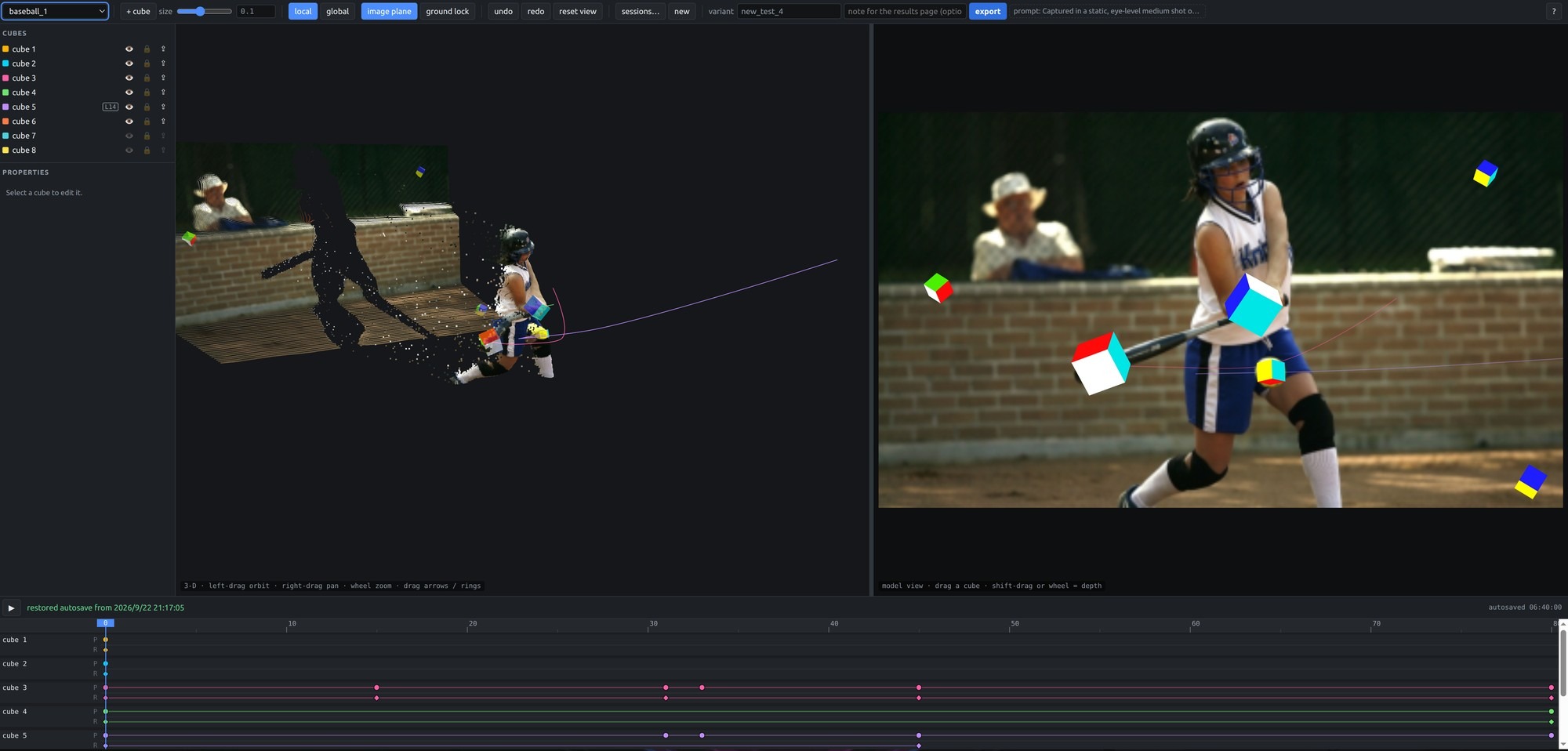}\\[5pt]
  \includegraphics[width=\linewidth]{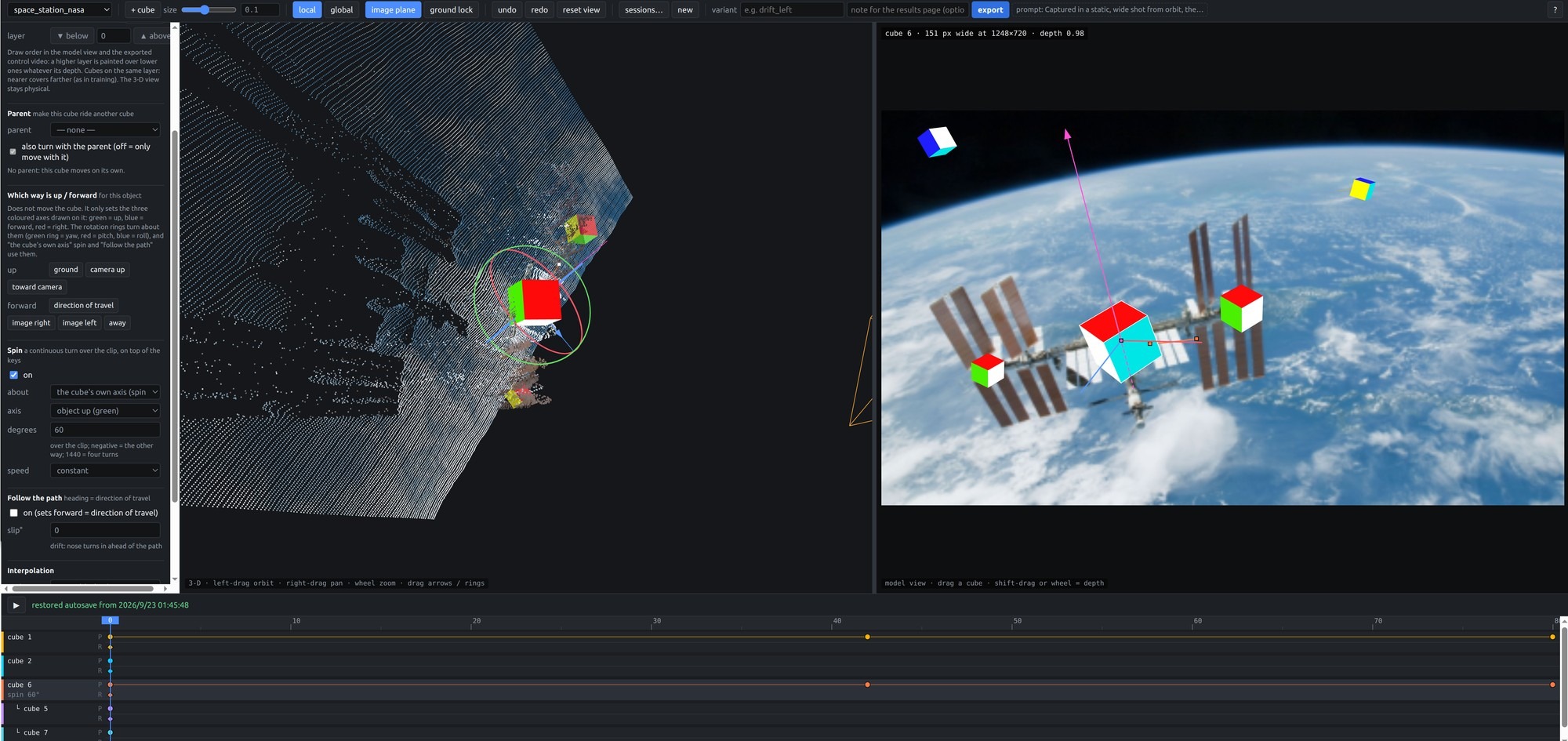}
  \caption{\textbf{3D Motion Editing Interface.} Two sessions: a batter and a space station. In each, the 3D viewer on the left shows the clip's reconstruction with its cubes and the rotation rings of the selected cube, the 2D viewer on the right shows the cubes projected on the video, and the timeline below holds the per-frame keys. Users translate and rotate cubes over time and export the condition for the model.}
  \label{fig:gui}
\end{figure}

The interface (Figure~\ref{fig:gui}) shows a clip's 3D reconstruction side by side with the original video, onto which all cubes are projected. Users place cubes anywhere in the scene and animate them on a keyframe timeline that stores position and rotation keys separately and interpolates between them with a selectable easing profile. Beyond per-frame poses, a cube can spin continuously about an arbitrary axis (e.g., a windmill hub or a helicopter rotor), or be attached to a parent cube so that it inherits the parent's translation and, optionally, its rotation.

A typical session proceeds as follows:
(i)~place a cube on the target object, or select one that the pipeline initialised at the nearest 3D point under the click, and key its 3D trajectory, checking in the 2D view that the projection moves smoothly and plausibly;
(ii)~for harder edits such as non-rigid objects or human motion, add more cubes on the object for stronger guidance, either as independent cubes on separately moving parts or as child cubes on parts that move rigidly with an existing one;
(iii)~add cubes on the background to hold the camera fixed or to specify a camera motion;
(iv)~draw inpainting masks over regions to be regenerated;
(v)~export the video, rendered cubes, and mask as a bundle for the model of Section~\ref{sec:model}.

\section{Evaluation settings}
\label{sec:appendix_setup}

\paragraph{Test Clips.}
The 128 test clips have 81 frames at $1248\times720$: 42 with people, 38 with animals, 29 with rigid objects and 19 with vehicles, drawn at random from held-out data.
Inpainting is run on the 100 test clips whose subject rectangle covers at most three quarters of the frame (30 people, 30 animals, 25 objects, 15 vehicles).
The rectangle is the extent of the subject's projected cubes over the clip.
The first five frames are kept and the rectangle is filled with grey on the remaining frames, as in training.
In image-to-video only the first frame is kept.

\paragraph{Evaluation Cubes.}
A person receives a cube on seven to ten joints chosen so that head, torso, arms and legs are all covered, drawn with a fixed seed per clip.
An object receives all of its verified rigid-part cubes, thinned by farthest-point sampling to 70\% when there are more than six, so that they are spread over the object rather than piled on one part.
As in training, a few cubes are placed on static background points.
Each cube is rendered only on the frames of its verified window.

\paragraph{Sampling Settings.}
Ours: 30 sampling steps, guidance scale 1, the VAE run on whole frames, and the switch from the high-noise to the low-noise expert at $\sigma_\tau = 0.9$, as in training.
VACE, based on Wan2.1-VACE-14B: 30 steps, guidance scale 5. The per-frame 2D box of the subject is drawn into the control frames and the inpainting mask is the same rectangle.
DaS, based on CogVideoX-5B image-to-video: 50 steps, guidance scale 6. The tracking video is rendered with SpatialTrackerV2 from the same 3D tracks, and its 49 output frames at $720\times480$ are resampled to 81 frames at $1248\times720$ before measurement.
3DTrajMaster, based on CogVideoX-5B with its trajectory injector and LoRA: 50 steps, guidance scale 6, 49 frames at $720\times480$. It receives one 6-DoF pose per latent frame taken from the subject's cube in the camera frame, and the first sentence of the caption as its entity prompt.
\revx{Wan-Move and TTM are run with their official sampling settings.}
All methods receive the same caption.

\paragraph{Metric Details.}
Position is measured with CoTracker3~\citep{karaev2024cotracker3} started at the first visible anchor of each dynamic cube on the generated video, and the reported error is the median over cubes and frames of the distance to the cube's projected centre, excluding the frames given as input.
PSNR, SSIM and LPIPS are computed inside the generated region on the same frames.
FVD uses I3D features on 16 frames per clip sampled evenly over the generated frames, at $224\times224$, between the generated videos and the source videos of the same set.
\rev{We measure rotation by running our rotation annotation pipeline on both the real source videos and the generated videos, and comparing the rotations recovered from the two.}

\section{User Study}
\label{sec:appendix_userstudy}

\begin{figure}[t]
  \centering
  \includegraphics[width=\linewidth]{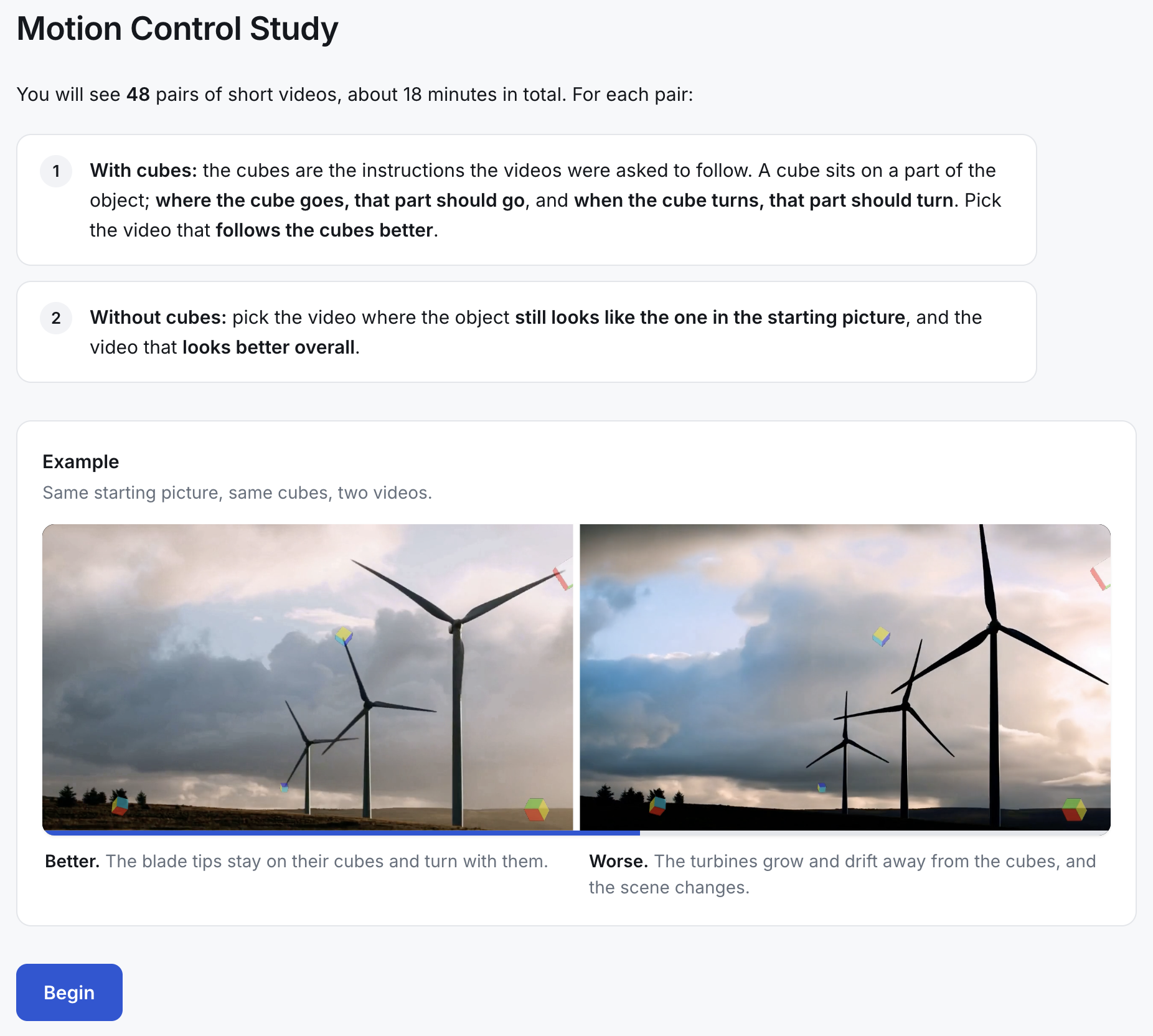}
  \caption{\textbf{User Study Instructions.} The page every participant reads first: the three questions to answer, and a worked example with a better and a worse video for the same cubes.}
  \label{fig:userstudy_intro}
\end{figure}

\begin{figure}[t]
  \centering
  \includegraphics[width=0.85\linewidth]{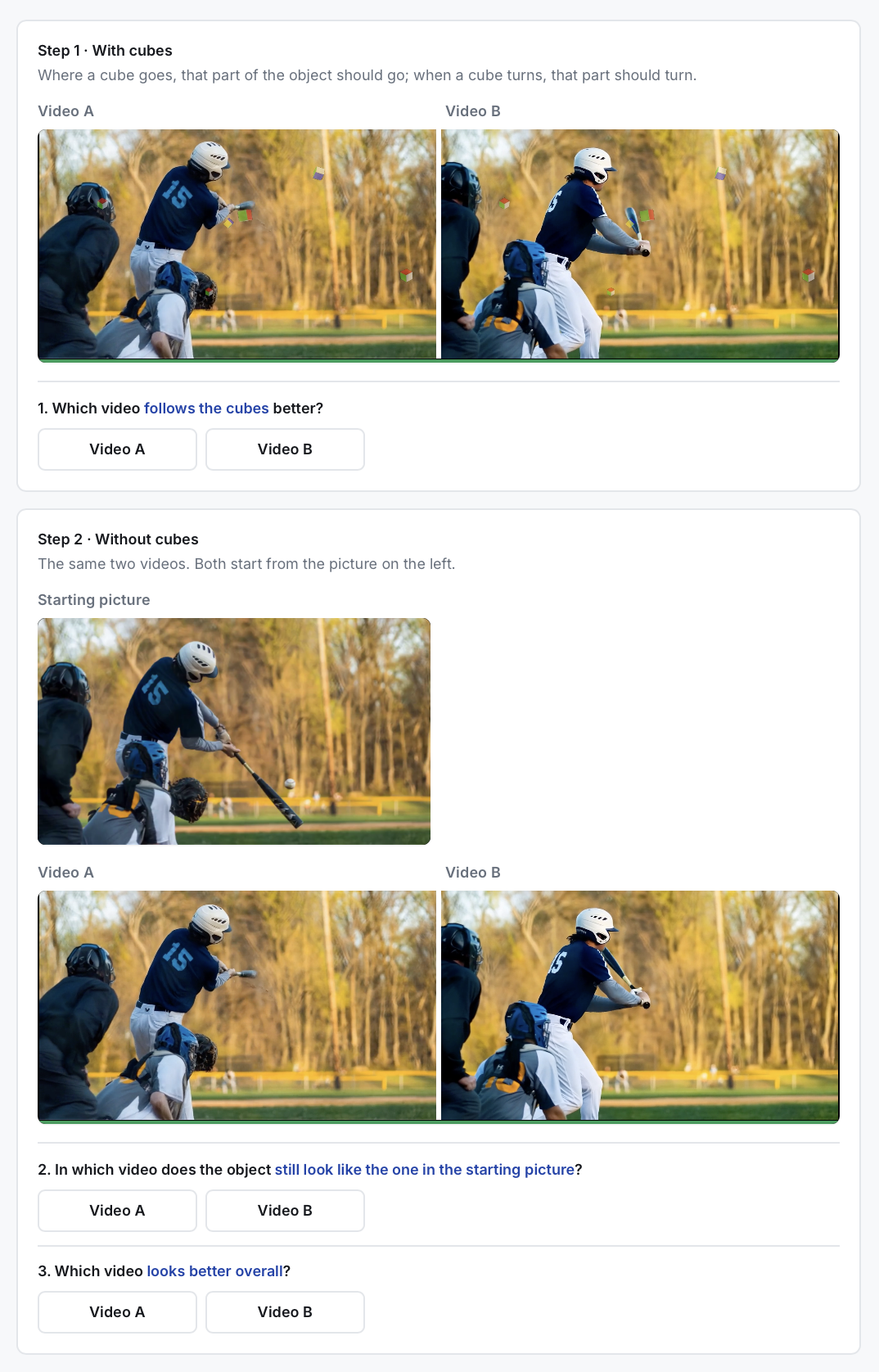}
  \caption{\textbf{User Study Interface.} Left, Step 1: the two videos side by side with the cubes drawn on them, and the question on motion. Right, Step 2: the same two videos without the cubes, next to the input frame, and the questions on the subject and on overall quality.}
  \label{fig:userstudy_pair}
\end{figure}

The study pairs our result with VACE, DaS and 3DTrajMaster on 16 edits, 48 pairs in total.
Each pair is shown as two videos side by side in random left--right order, first with the cubes drawn on both videos for the question on motion following, then without the cubes and next to the input frame for the questions on subject consistency and overall quality.
Figure~\ref{fig:userstudy_intro} shows the instructions and Figure~\ref{fig:userstudy_pair} one pair.
30 participants judged the 48 pairs in random order.

\ifshowstubs
\section{Still to write}
\todo{Pipeline details (verification checks, thresholds), training details, more qualitative results.}
\fi

\end{document}